\documentclass[twoside,11pt]{article}

\usepackage{jmlr2e}
\usepackage{amsmath}
\usepackage{tikz}

\ShortHeadings{Order-Invariant Online Learning and Exponential Families}{Lee and Toner}

\newtheorem{assumption}[theorem]{Assumption}

\newcommand{\R}{\mathbb{R}}
\newcommand{\E}{\mathbb{E}}
\newcommand{\X}{\mathcal{X}}
\newcommand{\Lcal}{\mathcal{L}}
\newcommand{\Flow}[2]{\Phi^{#1}_{#2}}
\newcommand{\txi}{\widetilde{\xi}}
\DeclareMathOperator{\Cov}{Cov}

\begin{document}

\title{Order-Invariant Online Learning Forces an Exponential Family}

\author{\name Thomas Lee$^*$ \email thomas.lee@mila.quebec \\
       \addr Chandar Research Lab, Polytechnique Montréal, Mila - Quebec AI Institute \\
       Montreal, Canada
       \AND
       \name William Toner$^*$ \email williamtoner@sakana.ai \\
       \addr Sakana AI\\
       Tokyo, Japan}

\maketitle
{\renewcommand{\thefootnote}{}\footnotetext{$^*$Joint first authors.}}

\begin{abstract}
In machine learning, one of the main remaining challenges is how to learn sequentially. When data is exchangeable, the order in which it arrives carries no information, so an ideal online learner should reach the same state whatever the data ordering. We ask when online natural-gradient descent, a common method for online learning, has this property. Treating each update as a flow, the effect of swapping two observations is measured by a Lie bracket, and order invariance means that these brackets vanish. We show that this happens if and only if the model is an exponential family and the learning rate after $\nu$ observations is $1/(\nu+d)$. The update is then the conjugate Bayesian update: a running average of the sufficient statistic. With a constant learning rate, natural-gradient descent is order dependent for every model. We also prove a more general result: for any preconditioner, if a gradient learner is order-invariant then its loss has the same form as an exponential family log-likelihood. Order invariance therefore requires that the features through which the data enter the loss are fixed in advance; they cannot be learned by the same updates.
\end{abstract}

\section{AI Disclosure}
We note that in this work we made heavy use of AI for both the proofs and the writing. However, we have also checked both for any errors. This work came about from discussions the authors had about the connections between the commutativity of updates and exponential families two years ago. Then, one of the authors recently asked Claude to formalise these connections and the result is this note. 

\section{Introduction}
Over the last few years, machine learning has made great progress in settings where the full training dataset is available at once. In online learning, by contrast, a learner has access to data only sequentially, and may not be able to revisit observations once they have been processed. While there has been progress in online learning, it has remained challenging, especially for models trained by gradient-based methods. To analyse online learning algorithms concretely, in this work we focus on a particular common form of data sequence, \textit{exchangeable} data. A sequence of observations is exchangeable if its joint distribution is invariant under permutations of the observations. This includes the familiar setting in which data are drawn independently from a common distribution, as well as more general settings. For exchangeable data, the order in which observations arrive carries no information about their joint distribution. Therefore, to measure the performance of an online learner we can ask whether it is order invariant: whether it produces the same final model regardless of the order in which the observations are processed. 

In this work we study a particular online learning algorithm, online natural-gradient descent. This algorithm has been suggested to be a particularly good online learner \citep{amari1998, khan2023}. For example, online natural-gradient descent is equivalent to an extended Kalman filter \citep{ollivier2018}. In online natural-gradient descent, the learner holds a point estimate $\theta\in\R^k$ of the parameter of a model $p(x;\theta)$ and, on observing $x$, moves $\theta$ along the natural gradient of the log-likelihood,
\[
\xi_x(\theta)=G(\theta)^{-1}\nabla \log p(x;\theta),
\]
where $G$ is the Fisher information \citep{amari1998}, at a learning rate that depends only on the number of observations seen so far. Natural gradients are a natural candidate for order invariance, since in some models they reproduce Bayesian updates exactly, and Bayesian updates do not depend on the order of exchangeable data.

To measure order invariance of online natural-gradient descent, we leverage Lie brackets. If two updates are applied in the two possible orders, the results differ, to leading order, by the bracket of the two updates. Order invariance is equivalent to the statement that all such brackets are zero. By analysing when Lie brackets vanish we arrive at our main result,
\begin{theorem}[main result, informal]
Train a smooth statistical model online by natural-gradient descent on the negative log-likelihood, with a learning rate that depends only on the number of observations seen. The result is independent of the order of the data if and only if the model is an exponential family and the learning rate after $\nu$ observations is $1/(\nu+d)$ for a constant $d$.
\end{theorem}
This demonstrates the relationship between exponential families and natural gradients in online learning.

\paragraph{Why this result matters:}
\begin{enumerate}
\item In an exponential family the data enter the model only through a fixed map $T:\X\to\R^k$, and the order-invariant learner does nothing more than average $T(x)$ over the observations. So a learner of this kind can be order invariant only if the features it extracts from the data are fixed before learning starts. A model that learns its own features with these updates is order dependent, and no learning-rate schedule that depends only on the count repairs this.
\item The learning rate is not free. Order invariance forces $1/(\nu+d)$ exactly; in particular a constant learning rate is order dependent for every model (Lemma~\ref{lem:recency}). With the forced rate, each update is the conjugate Bayesian update and $d$ is the prior pseudo-count.
\item The vector field $[\xi_x,\xi_y]-(\xi_y-\xi_x)$ vanishes for all $x,y$ exactly when the model is an exponential family. For any other model it is a local, computable measure of how much the order of $x$ and $y$ matters.
\end{enumerate}

We also prove a more general result for any (preconditioned) gradient descent learner: 
\begin{theorem}[generalised main result, informal]
Train a smooth statistical model online by (preconditioned) gradient descent on a given loss with a learning rate that depends only on the number of observations seen. If the result is independent of the order of the data then the model's loss has the same form as an exponential family's log-likelihood and the learning rate after $\nu$ observations is $1/(\rho\nu+d)$ for constants $\rho$ and $d$.
\end{theorem}
where Proposition~\ref{prop:general} gives the formalised version of the result. The result means that, as in the online natural gradient case, to achieve order invariance features need to be fixed and updates consist of adding to a running sum of features.

\paragraph{Scope.} The result concerns learners whose whole state is a point estimate of fixed dimension together with a count. Learners that carry more state, such as a replay buffer or a full posterior, are not covered. We treat the consequences of exact invariance only. How small the order dependence can be made in an expressive model is a separate question, for which the bracket above is the natural starting point and has been looked at in previous works \citep{dherin2023implicit}.

\section{Related work}\label{sec:related}
The natural gradient is due to \citet{amari1998}. Online natural-gradient descent with a $1/t$ learning rate is known to coincide with an extended Kalman filter \citep{ollivier2018}, and in an exponential family it reduces to a running average of the sufficient statistic. Our contribution is the converse: exact order invariance can happen in no other model and at no other learning rate.

The Pitman--Koopman--Darmois theorem \citep{darmois1935,koopman1936,pitman1936} states that, among sufficiently regular models with fixed support, only exponential families admit a sufficient statistic whose dimension stays bounded as the sample grows. Our result is an online counterpart. An order-invariant learner's state plays the role of a sufficient statistic of fixed dimension, and the conclusion is the same family. The hypotheses differ: we assume nothing about sufficiency, only that a specific update rule commutes.

The conjugate-prior interpretation of the running average is due to \citet{diaconis1979}. The use of Lie brackets of update operators to decide when a finite-dimensional recursive estimator exists goes back to the estimation algebra of nonlinear filtering \citep{brockett1981nonlinear}.

\section{Setup}\label{sec:setup}

\paragraph{Notation:} For a real-valued function $f$ of $\theta$, $\nabla f$ is its gradient and $\nabla^2f$ its Hessian. For a vector-valued function or vector field $X$, $DX$ is its Jacobian matrix. We write $\partial_j$ for $\partial/\partial\theta_j$.

\paragraph{The model:} Let $p(x;\theta)$ be a family of densities on a sample space $\X$, indexed by $\theta$ in an open, connected set $\Theta\subseteq\R^k$. Write $\ell_x(\theta)=\log p(x;\theta)$ and let $\E_\theta$ denote expectation over $X\sim p(\cdot\,;\theta)$.

\begin{assumption}[Regular model]\label{ass:regular}
\begin{enumerate}
\item[]
\item[(i)] $p(x;\theta)>0$ for all $x$ and $\theta$.
\item[(ii)] $\ell_x$ is twice continuously differentiable in $\theta$ for every $x$.
\item[(iii)] The Fisher information $G(\theta)=\E_\theta\bigl[\nabla\ell_X\,\nabla\ell_X^\top\bigr]$ is positive definite and continuously differentiable.
\item[(iv)] The usual score identities hold: $\E_\theta[\nabla\ell_X]=0$ and $\E_\theta[\nabla^2\ell_X]=-G(\theta)$.
\end{enumerate}
\end{assumption}

Condition (iv) holds whenever $\int p(x;\theta)\,dx=1$ may be differentiated twice under the integral sign; on a finite sample space it is automatic. Condition (i) excludes families whose support moves with $\theta$, such as the uniform distribution on $(0,\theta)$.

\paragraph{Exponential families:} The model is an \emph{exponential family} if, by definition,
\begin{equation}\label{eq:expfam}
p(x;\theta)=h(x)\exp\bigl(\eta(\theta)\cdot T(x)-A(\theta)\bigr)
\end{equation}
for functions $T:\X\to\R^k$ and $h:\X\to(0,\infty)$ of the observation, and $\eta:\Theta\to\R^k$ and $A:\Theta\to\R$ of the parameter. $T(x)$ is the \emph{sufficient statistic} of $x$. The \emph{natural parameters} $\eta(\theta)$ are the weights placed on the components of $T$, and $A$ normalises. We always assume that $\eta$ is twice continuously differentiable with invertible Jacobian, so that $\eta$ is a valid local relabelling of $\theta$. A second relabelling is by the \emph{mean parameters}
\[
\mu(\theta)=\E_\theta[T(X)] .
\]

\paragraph{The learner:} The natural-gradient update field of an observation $x$ is the vector field
\[
\xi_x=G^{-1}\nabla\ell_x
\]
on $\Theta$. Moving along $\xi_x$ is natural-gradient descent on the loss $-\ell_x$. This field does not depend on how the model is parametrised: if $\varphi=\varphi(\theta)$ is another coordinate system, then $\nabla_\theta\ell=(D\varphi)^\top\nabla_\varphi\ell$ and $G_\theta=(D\varphi)^\top G_\varphi(D\varphi)$, so the field computed in the coordinates $\varphi$ is $(D\varphi)\,\xi_x$, which is the same vector field expressed in the new coordinates. We may therefore compute $\xi_x$ in whichever coordinates are convenient.

The learner's state is a pair $(\theta,\nu)$, where $\nu$ counts the observations processed so far. The learning rate $g(\nu)>0$ is a continuously differentiable function of the count, defined on an open interval $I$. On observing $x$, the learner follows the flow
\begin{equation}\label{eq:flow}
\dot\theta=g(\nu)\,\xi_x(\theta),\qquad \dot\nu=1
\end{equation}
for one unit of time. Equivalently, it follows the \emph{counted update field}
\[
\txi_x=g(\nu)\,\xi_x+\frac{\partial}{\partial\nu}
\]
on $\Theta\times I$ for unit time; the second term simply says that the count advances at unit speed. We use a flow rather than the discrete step $\theta\mapsto\theta+g\,\xi_x(\theta)$ because the discrete step depends on the choice of coordinates on $\Theta$ and the flow does not. Little is lost by this: one unit of flow time is one observation, the flow agrees with the discrete step to first order in $g$, and discrete steps have the same order dependence as the flow, as we show at the end of this section.

\paragraph{Lie brackets:} For vector fields $X,Y$ on an open subset of $\R^n$, the Lie bracket is the vector field
\[
[X,Y]=(DY)\,X-(DX)\,Y .
\]
If $\Flow{X}{t}$ denotes the flow of $X$ for time $t$, then
\begin{equation}\label{eq:orderdefect}
\Flow{Y}{t}\circ\Flow{X}{t}(\theta)-\Flow{X}{t}\circ\Flow{Y}{t}(\theta)=t^2\,[X,Y](\theta)+O(t^3)
\end{equation}
as illustrated in Figure~\ref{fig:bracket} and derived in Appendix~\ref{app:bracket}. The bracket is the leading-order effect of exchanging two updates. We use three standard facts \citep[Chapters 8--9]{lee2013}.
\begin{enumerate}
\item[(B1)] \emph{Commuting.} $[X,Y]=0$ if and only if the flows of $X$ and $Y$ commute, for all durations over which the flows stay in the domain.
\item[(B2)] \emph{Product rule.} For a real-valued function $f$, $[X,fY]=(\nabla f\cdot X)\,Y+f\,[X,Y]$.
\item[(B3)] \emph{Coordinates.} The bracket does not depend on the coordinates in which it is computed.
\end{enumerate}

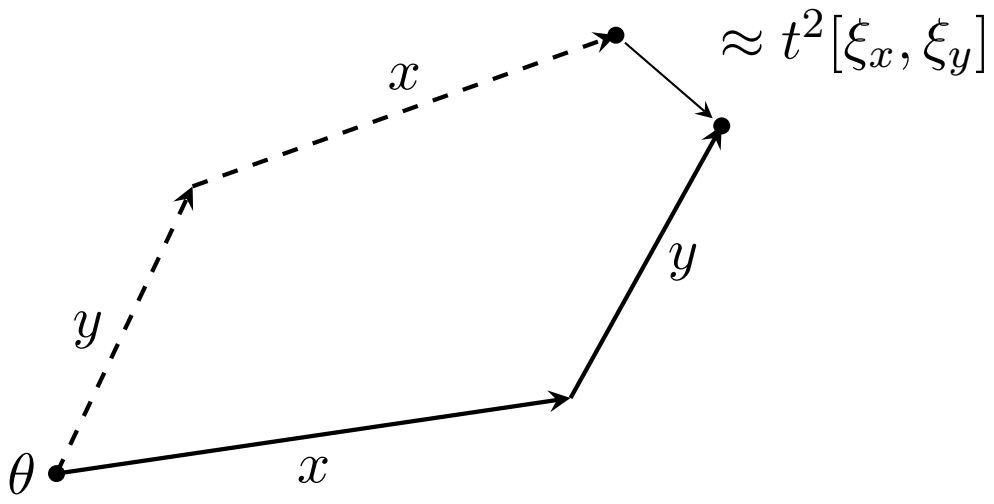
\begin{figure}[t]
\centering
\begin{tikzpicture}[>=stealth]
\fill (0,0) circle (1.6pt);
\node[left] at (0,0) {$\theta$};
\draw[->,thick] (0,0) -- node[below] {$x$} (3.4,0.5);
\draw[->,thick] (3.4,0.5) -- node[right] {$y$} (4.4,2.3);
\draw[->,thick,dashed] (0,0) -- node[left] {$y$} (0.9,1.9);
\draw[->,thick,dashed] (0.9,1.9) -- node[above] {$x$} (3.7,2.9);
\fill (4.4,2.3) circle (1.6pt);
\fill (3.7,2.9) circle (1.6pt);
\draw[->] (3.76,2.85) -- (4.34,2.35);
\node[right] at (4.25,2.85) {$\approx t^2[\xi_x,\xi_y]$};
\end{tikzpicture}
\caption{Two updates applied in the two possible orders, each for time $t$. The end points differ, to leading order, by $t^2$ times the Lie bracket of the update fields.}
\label{fig:bracket}
\end{figure}

\paragraph{Order invariance:} We start by defining what an order invariant learner formally means. 
\begin{definition}
The learner is \emph{order invariant} if $[\txi_x,\txi_y]=0$ for all $x,y\in\X$.
\end{definition}
By (B1), the updates of an order-invariant learner commute. So, as long as the learner stays inside $\Theta$, the state reached after $x_1,\dots,x_n$ is the same whichever order they arrive in. Our definition is stronger than this: by (B1), the updates must commute when run for any length of time, not only for the one unit of time that an observation takes. This makes our definition sufficient for order invariant updates, not necessary. However, it is the leading order condition, the result of swapping two updates changes the resulting state by $[\txi_x,\txi_y]$ up to third order, from Eq.~\ref{eq:orderdefect}.

The bracket of two counted fields can be written in terms of the uncounted ones. On $\Theta\times I$, with coordinates $(\theta,\nu)$,
\[
\txi_y=\begin{pmatrix}g(\nu)\,\xi_y(\theta)\\ 1\end{pmatrix},
\qquad
D\txi_y=\begin{pmatrix}g\,D\xi_y & g'\,\xi_y\\ 0&0\end{pmatrix},
\qquad
(D\txi_y)\,\txi_x=\begin{pmatrix}g^2\,(D\xi_y)\,\xi_x+g'\,\xi_y\\ 0\end{pmatrix}.
\]
Subtracting the same expression with $x$ and $y$ exchanged,
\begin{equation}\label{eq:counted}
[\txi_x,\txi_y]=g(\nu)^2\,[\xi_x,\xi_y]+g'(\nu)\,(\xi_y-\xi_x).
\end{equation}
The first term is the order effect of the updates themselves. The second arises because the update applied second is applied at a different learning rate. Order invariance asks that the two cancel.

The same two terms govern ordinary discrete steps. If two consecutive discrete steps use learning rates $\epsilon_1$ and then $\epsilon_2$, then applying $x$ before $y$, rather than $y$ before $x$, changes the result by
\[
\epsilon_1\epsilon_2\,[\xi_x,\xi_y]+(\epsilon_2-\epsilon_1)\,(\xi_y-\xi_x)
\]
up to third-order terms in the learning rates. So the bracket is not an artefact of the flow: it is what governs ordinary training at small learning rates. The flow makes the statement exact and independent of coordinates, and for exponential families in mean coordinates the flow \emph{is} a discrete step (Proposition~\ref{prop:easy}).

For the Bernoulli model the two terms cancel exactly when $g(\nu)=1/(\nu+d)$, and the update is then a running average of the observations (Example~\ref{ex:bernoulli}, Appendix~\ref{app:examples}). The rest of the paper shows that this example is typical of exponential families, and that nothing else behaves this way.

\section{Results}\label{sec:main}

\subsection{A constant learning rate never works}

\begin{lemma}\label{lem:recency}
For a regular model, every $x\in\X$ and every $\theta\in\Theta$,
\[
\E_{Y\sim p(\cdot;\theta)}\bigl[\xi_x,\xi_Y\bigr](\theta)=-\xi_x(\theta).
\]
\end{lemma}
The proof is in Appendix~\ref{app:recency}. Since $G$ is positive definite, $\xi_x(\theta)\neq0$ for some $x$, so the fields $\xi_x$ never all commute. By \eqref{eq:counted}, a constant learning rate gives $[\txi_x,\txi_y]=g^2[\xi_x,\xi_y]$. So natural-gradient descent with a constant learning rate is order dependent for every regular model. The lemma also says how: on average, an update that is followed by another loses part of its effect, as in Example~\ref{ex:bernoulli} (Appendix~\ref{app:examples}). The only way to compensate is the second term in \eqref{eq:counted}, a learning rate that decays with the count.

\subsection{Exponential families are order invariant}

\begin{proposition}\label{prop:easy}
Let $p$ be a regular model that is an exponential family \eqref{eq:expfam}. Then:
\begin{enumerate}
\item[(a)] The mean parameters $\mu$ are a local coordinate system on $\Theta$, and in these coordinates $\xi_x=T(x)-\mu$.
\item[(b)] $[\xi_x,\xi_y]=\xi_y-\xi_x$ for all $x,y$.
\item[(c)] With $g(\nu)=1/(\nu+d)$ the learner is order invariant. Started from $(\theta_0,\nu_0)$ and shown $x_1,\dots,x_n$, it reaches a state $\theta_n$ with
\[
\mu(\theta_n)=\frac{n_0\,\mu(\theta_0)+\sum_{t=1}^nT(x_t)}{n_0+n},\qquad n_0=\nu_0+d,
\]
provided the flows remain in $\Theta$.
\end{enumerate}
\end{proposition}

The proof is in Appendix~\ref{app:easy}. The learner's state is thus a running average of the sufficient statistic, started from $\mu(\theta_0)$ with weight $n_0$. This is the conjugate Bayesian update: under the conjugate prior with mean $\mu(\theta_0)$ and pseudo-count $n_0$, whenever that prior is proper, the posterior mean of $\mu$ after $x_1,\dots,x_n$ is exactly $\mu(\theta_n)$ \citep{diaconis1979}. In the coordinates $\mu$ the unit-time flow coincides with the discrete step of size $1/(\nu+d+1)$, the familiar $1/t$ learning rate.

\subsection{Order invariance forces an exponential family}

\begin{theorem}\label{thm:main}
Let $p$ be a regular model on an open, connected $\Theta\subseteq\R^k$, and let the learning rate $g:I\to(0,\infty)$ be a continuously differentiable function of the count $\nu$. If the learner is order invariant, that is, $[\txi_x,\txi_y]=0$ for all $x,y$, then
\[
g(\nu)=\frac{1}{\nu+d}
\]
for some constant $d$, and the model is an exponential family:
\[
p(x;\theta)=h(x)\exp\bigl(\eta(\theta)\cdot T(x)-A(\theta)\bigr)\qquad\text{for all }x\in\X,\ \theta\in\Theta,
\]
where $T:\X\to\R^k$ and $\eta:\Theta\to\R^k$ has invertible Jacobian everywhere.
\end{theorem}

Together with Proposition~\ref{prop:easy} this is an equivalence: a regular model admits an order-invariant natural-gradient learner if and only if it is an exponential family, and the learning rate is then $1/(\nu+d)$.

\paragraph{Idea of the proof.} The proof has four steps; the details are in Appendix~\ref{app:main}.

\emph{The learning rate.} Order invariance says that the two terms of \eqref{eq:counted} cancel for every pair $x,y$. Averaging over $y$ drawn from the model and using Lemma~\ref{lem:recency} gives $g'=-g^2$, so $g(\nu)=1/(\nu+d)$. The condition then reads $[\xi_x,\xi_y]=\xi_y-\xi_x$.

\emph{Commuting fields.} The update fields $\xi_x$ do not commute, but their differences do. Fix any point $a_0$ of the sample space and let $Z_x=\xi_x-\xi_{a_0}$ be the update field of $x$ minus the update field of $a_0$. A one-line computation from $[\xi_x,\xi_y]=\xi_y-\xi_x$ gives $[Z_x,Z_y]=0$ for all $x,y$.

\emph{Constant coefficients.} Recall that $k$ is the number of parameters. We show that there are $k$ points $a_1,\dots,a_k$ of the sample space whose fields $Z_{a_1},\dots,Z_{a_k}$ form a basis of $\R^k$ at every $\theta$. Every other field can then be expanded in this basis,
\[
Z_x(\theta)=\sum_{i=1}^kT_i(x,\theta)\,Z_{a_i}(\theta).
\]
In a general model the coefficients $T_i$ would change with $\theta$. Here they cannot, because all the fields commute. Commuting basis fields are the coordinate directions of some coordinate system $u$, so that $Z_{a_i}=\partial/\partial u_i$. In these coordinates the bracket of $Z_{a_j}$ with $Z_x$ is $\sum_i(\partial T_i/\partial u_j)\,Z_{a_i}$, and it is zero only if every $\partial T_i/\partial u_j$ is zero. So $T_i$ does not depend on $\theta$: it is a function $T_i(x)$ of the observation alone.

\emph{Integration.} By definition $Z_x$ is the natural gradient of $\log\bigl(p(x;\theta)/p(a_0;\theta)\bigr)$. Write $\eta_i(\theta)=\log\bigl(p(a_i;\theta)/p(a_0;\theta)\bigr)$. Since the $T_i(x)$ are constants, the expansion above says that $\log\bigl(p(x;\theta)/p(a_0;\theta)\bigr)$ and $\sum_iT_i(x)\,\eta_i(\theta)$ have the same gradient in $\theta$. They therefore differ by a quantity that depends on $x$ alone, and this is the exponential-family form \eqref{eq:expfam}.

\begin{remark}[What $T$ is]
$T(x)$ is the list of coefficients that expresses the update for $x$ in terms of the updates for $k+1$ fixed points $a_0,\dots,a_k$ of the sample space:
\[
\xi_x-\xi_{a_0}=\sum_{i=1}^kT_i(x)\,\bigl(\xi_{a_i}-\xi_{a_0}\bigr).
\]
In any regular model such coefficients exist near a given $\theta$, but they change with $\theta$. Order invariance makes them the same at every $\theta$, so $T(x)$ is a property of the observation alone: a fixed feature vector. The points $a_0,\dots,a_k$ are not data. They play the role of a basis, with $T(a_0)=0$ and $T(a_i)$ the $i$th unit vector, and the choice does not matter: other reference points change $T$ and $\eta$ by an invertible affine map and describe the same family.
\end{remark}

Appendix~\ref{app:examples} gives a model that is not order invariant, the normal density with mean $\theta$ and standard deviation $\theta$ (Example~\ref{ex:curved}).

\section{Discussion}\label{sec:discussion}

\subsection{What an order-invariant learner looks like}

Theorem~\ref{thm:main} and Proposition~\ref{prop:easy} describe the order-invariant learner completely. There is a fixed map $T:\X\to\R^k$, with as many components as the model has parameters. The learner's state is, in the coordinates $\mu$, the running average of $T(x_t)$. The model's dependence on an observation, $\log p(x;\theta)=\eta(\theta)\cdot T(x)-A(\theta)+\log h(x)$, runs through the same $T$. Learning changes the weights $\eta$ placed on the features $T(x)$; it never changes the features.

This is the precise sense in which order invariance costs expressivity. The map $T$ may be rich, for example the output of a network trained beforehand and then frozen. But it must be fixed before the online learning starts, and its dimension is the number of parameters being learned. Whatever makes a model's representation of $x$ depend on $\theta$ also makes its updates order dependent.

\subsection{Other losses and preconditioners}

One might hope to recover order invariance by replacing the log-likelihood with another loss, or the Fisher information with another preconditioner. This does not help: the same structure is forced on every learner of this kind.

Consider a learner with an arbitrary loss $\Lcal_x(\theta)$ for each observation and an arbitrary preconditioner $G(\theta)$, a symmetric positive-definite matrix that may depend on $\theta$ but not on the data. On observing $x$ it follows the preconditioned gradient
\[
\xi_x=-G^{-1}\nabla\Lcal_x
\]
at a rate $g(\nu)$, exactly as in \eqref{eq:flow}. Taking $G=I$ gives plain gradient descent; taking $\Lcal_x=-\ell_x$ and $G$ the Fisher information gives the learner of Section~\ref{sec:main}. We keep one assumption: at every $\theta$, the differences $\xi_x-\xi_{x_0}$ between the updates for the various observations and that for one fixed observation $x_0$ span $\R^k$. This says that the data can push the parameter in every direction. For likelihoods it was automatic (Step 3 of the proof of Theorem~\ref{thm:main}, Appendix~\ref{app:main}).

\begin{proposition}\label{prop:general}
Let $\Theta\subseteq\R^k$ be open and connected, let the losses $\Lcal_x$ be twice continuously differentiable and $G$ continuously differentiable, and let the learning rate $g:I\to(0,\infty)$ be continuously differentiable. Suppose the spanning assumption above holds. If the learner is order invariant, then:
\begin{enumerate}
\item[(a)] The learning rate is $g(\nu)=1/(\rho\nu+d)$ for constants $\rho$ and $d$.
\item[(b)] There is a fixed map $T:\X\to\R^k$ such that, for all $x\in\X$ and all $\theta\in\Theta$,
\[
\Lcal_x(\theta)=B(\theta)-\eta(\theta)\cdot T(x)+c(x),
\]
where $\eta:\Theta\to\R^k$ has invertible Jacobian.
\item[(c)] Around every point of $\Theta$ there are coordinates $\mu$ in which
\[
\xi_x=T(x)+b-\rho\,\mu\qquad\text{for all }x\in\X,
\]
with $b$ a constant vector.
\end{enumerate}
\end{proposition}

The proof is in Appendix~\ref{app:general}, and is very similar to that of Theorem~\ref{thm:main}.

\paragraph{The loss is forced.} Compare (b) with the negative log-likelihood of an exponential family, $-\ell_x(\theta)=A(\theta)-\eta(\theta)\cdot T(x)-\log h(x)$. They have the same form. So an order-invariant loss must depend on the data in the way an exponential-family likelihood does: through a fixed feature map $T$, with as many components as there are parameters, entering linearly. No choice of preconditioner changes this.

\paragraph{The learner is a running sum.} Part (c) says what the learner does with those features. Let $\mu$ be the learner's parameter in the coordinates of (c), and divide it by the current learning rate to get the rescaled state
\[
s=\frac{\mu}{g(\nu)}=(\rho\nu+d)\,\mu .
\]
While the learner processes an observation $x$, it follows the flow \eqref{eq:flow}, so $\dot\nu=1$ and $\dot\mu=g(\nu)\,\xi_x$, and $s$ changes at the rate
\[
\dot s=\rho\,\mu+(\rho\nu+d)\,g(\nu)\,\bigl(T(x)+b-\rho\,\mu\bigr)=T(x)+b .
\]
This rate is constant, so over the unit of time spent on $x$, $s$ increases by exactly $T(x)+b$. After $x_1,\dots,x_n$,
\[
s_n=s_0+\sum_{t=1}^n\bigl(T(x_t)+b\bigr).
\]
The learner stores a running sum of fixed features and nothing else; its parameter is recovered as $\mu=g(\nu)\,s$. With $\rho=1$ and $b=0$ this is the running average of Proposition~\ref{prop:easy}.

\paragraph{Two examples:} The only freedom the general setting adds is the constant $\rho$.
\begin{itemize}
\item \emph{Squared error,} $\Lcal_x(\theta)=\tfrac12\|\theta-x\|^2$ with $G=I$. Here $\xi_x=x-\theta$, so $T(x)=x$ and $\rho=1$. The order-invariant learning rate is $1/(\nu+d)$, and $\theta$ is the running mean of the data.
\item \emph{Linear loss,} $\Lcal_x(\theta)=-\theta\cdot T(x)$ with $G=I$. Here $\xi_x=T(x)$ and $\rho=0$. The order-invariant learning rate is constant, and $\theta$ is a running sum.
\end{itemize}
Lemma~\ref{lem:recency} shows that likelihoods with the Fisher preconditioner always have $\rho=1$.

Parts (a) and (c) do not use the fact that the updates are gradients. They hold for any family of update directions $\xi_x$ satisfying the spanning assumption.

\section{Conclusion}
Online natural-gradient descent is order invariant exactly for exponential families, and exactly at the learning rate $1/(\nu+d)$. In that case it is conjugate Bayesian updating, and the learner's state is a running average of a fixed statistic. The same structure is forced for any loss and any preconditioner. A learner that holds a fixed-size point estimate and updates it by gradients can therefore be indifferent to the order of its data, or can learn the features through which it sees the data, but not both.

\section{Limitations}
\paragraph{Flows and steps:} We model an update as a flow for unit time. A discrete step agrees with the flow only to first order in the learning rate, and discrete steps depend on the parametrisation. For exponential families in mean coordinates the two coincide.

\paragraph{Exact invariance:} We characterise when order dependence vanishes exactly, not when it is small. The field $[\xi_x,\xi_y]-(\xi_y-\xi_x)$ measures the departure, and bounding it for expressive models is open.

\paragraph{State:} The learner's state is $(\theta,\nu)$ and the learning rate depends on $\nu$ alone. Learners with additional state, or with learning rates that depend on the data, fall outside the result.

\newpage
\bibliography{refs}

\appendix

\section{Lie brackets and sequential updates}\label{app:bracket}

We verify \eqref{eq:orderdefect}. Let $X,Y$ be smooth vector fields on an open subset of $\R^n$. Along an integral curve of $X$ we have $\ddot\theta=(DX)\dot\theta$, so $\Flow{X}{t}(\theta)=\theta+tX+\tfrac{t^2}{2}(DX)X+O(t^3)$, with all fields evaluated at $\theta$. Then
\begin{align*}
\Flow{Y}{t}\bigl(\Flow{X}{t}(\theta)\bigr)
&=\theta+tX+\tfrac{t^2}{2}(DX)X+t\,Y(\theta+tX)+\tfrac{t^2}{2}(DY)Y+O(t^3)\\
&=\theta+t(X+Y)+\tfrac{t^2}{2}\bigl((DX)X+(DY)Y\bigr)+t^2(DY)X+O(t^3).
\end{align*}
The term $t^2(DY)X$ arises because the $Y$-update is applied at a state that the $X$-update has already moved. Exchanging the roles of $X$ and $Y$ and subtracting,
\[
\Flow{Y}{t}\circ\Flow{X}{t}(\theta)-\Flow{X}{t}\circ\Flow{Y}{t}(\theta)=t^2\bigl((DY)X-(DX)Y\bigr)+O(t^3)=t^2[X,Y](\theta)+O(t^3).
\]

For an exponential family in mean coordinates the order effect can be computed exactly, because the update fields are affine. With $\xi_x=T(x)-\mu$,
\[
\Flow{\xi_y}{t}\circ\Flow{\xi_x}{t}(\mu)-\Flow{\xi_x}{t}\circ\Flow{\xi_y}{t}(\mu)=(1-e^{-t})^2\bigl(T(y)-T(x)\bigr),
\]
and for discrete steps of size $\epsilon$ the difference between the two orders is exactly $\epsilon^2\bigl(T(y)-T(x)\bigr)=\epsilon^2[\xi_x,\xi_y]$. In both cases the observation applied second counts for more, which is what the decaying learning rate corrects.

\section{Examples}\label{app:examples}

\begin{example}[Bernoulli]\label{ex:bernoulli}
Let $p(x;\theta)=\theta^x(1-\theta)^{1-x}$ for $x\in\{0,1\}$ and $\theta\in(0,1)$. Then $\nabla\ell_x=(x-\theta)/(\theta(1-\theta))$ and $G=1/(\theta(1-\theta))$, so
\[
\xi_x=x-\theta .
\]
The update pulls the estimate towards the observation. Since $D\xi_x=-1$ for both values of $x$,
\[
[\xi_x,\xi_y]=-(x-\theta)+(y-\theta)=y-x=\xi_y-\xi_x .
\]

\emph{Constant learning rate.} The flow $\dot\theta=g\,(x-\theta)$ for unit time moves $\theta$ a fixed fraction $1-e^{-g}$ of the way to $x$. After two observations the second has moved the estimate by that fraction, while the effect of the first has since been shrunk by $e^{-g}$. Later observations count for more, and the order matters.

\emph{Learning rate $1/(\nu+d)$.} The flow is $\dot\theta=(x-\theta)/(\nu+d)$, which says $\frac{d}{d\nu}\bigl[(\nu+d)\,\theta\bigr]=x$. One observation therefore sends
\[
\theta\ \longmapsto\ \frac{(\nu+d)\,\theta+x}{\nu+d+1}.
\]
This is a running average, in which every observation has the same weight, and the order does not matter. In terms of \eqref{eq:counted}: $g^2\,(y-x)+g'\,(y-x)=0$ exactly when $g'=-g^2$, that is, $g=1/(\nu+d)$. The same update is the posterior mean under a Beta prior with mean $\theta$ and pseudo-count $\nu+d$.
\end{example}

\begin{example}[A curved family]\label{ex:curved}
Let $p(x;\theta)$ be the normal density with mean $\theta$ and standard deviation $\theta$, for $\theta>0$. Here
\[
\nabla\ell_x=\frac{x^2-x\theta-\theta^2}{\theta^3},\qquad G=\frac{3}{\theta^2},\qquad\xi_x=\frac{x^2-x\theta-\theta^2}{3\theta},
\]
and a short calculation gives
\[
[\xi_x,\xi_y]-(\xi_y-\xi_x)=\frac{(y-x)\bigl(xy-(x+y)\theta+2\theta^2\bigr)}{9\theta^2},
\]
which is not zero. By Theorem~\ref{thm:main}, no learning-rate schedule makes natural-gradient learning of this model order invariant. The reason is visible in the density: its dependence on $x$ runs through two statistics, $x$ and $x^2$, but the learner stores a single number. It cannot keep both running sums, so what it retains of an observation depends on the state it was in when the observation arrived.
\end{example}

\section{Proof of Lemma~\ref{lem:recency}}\label{app:recency}

By definition, $[\xi_x,\xi_y]=(D\xi_y)\,\xi_x-(D\xi_x)\,\xi_y$. We take the expectation over $y$ of each term.

For the second term, $\E_\theta[\xi_Y]=G^{-1}\,\E_\theta[\nabla\ell_Y]=0$ because the score has mean zero.

For the first term we need $\E_\theta[D\xi_Y]$. Since $\xi_y=G^{-1}\nabla\ell_y$ and $G$ depends on $\theta$, the product rule gives
\[
\partial_j\xi_y=G^{-1}\,\partial_j\nabla\ell_y+(\partial_jG^{-1})\,\nabla\ell_y .
\]
The matrix $\partial_jG^{-1}$ does not depend on $y$, so the last term has expectation $(\partial_jG^{-1})\,\E_\theta[\nabla\ell_Y]=0$. Hence, by Assumption~\ref{ass:regular}(iv),
\[
\E_\theta[D\xi_Y]=G^{-1}\,\E_\theta[\nabla^2\ell_Y]=G^{-1}(-G)=-I .
\]
Putting the two together, $\E_\theta[\xi_x,\xi_Y]=(-I)\,\xi_x-(D\xi_x)\cdot0=-\xi_x$. \hfill$\blacksquare$

\section{Proof of Proposition~\ref{prop:easy}}\label{app:easy}

\emph{(a)} The field $\xi_x$ does not depend on the parametrisation (Section~\ref{sec:setup}), so we may compute it in the natural parameters $\eta$. There $\ell_x=\eta\cdot T(x)-A+\log h(x)$, with $A$ regarded as a function of $\eta$, so the score is $T(x)-\nabla_\eta A$. The score has mean zero, so $\nabla_\eta A=\E_\theta[T]=\mu$, and
\[
\text{score}=T(x)-\mu,\qquad G=\Cov_\theta(T)=:\Sigma .
\]
The Hessian of $\ell_x$ is the derivative of the score, $-D_\eta\mu$, which is the same for every $x$. The identity $\E_\theta[\nabla^2\ell_X]=-G$ therefore says $D_\eta\mu=\Sigma$. Two things follow. First, $\Sigma$ is invertible, so $\mu$ is a local coordinate system. Second, in the coordinates $\eta$ we have $\xi_x=\Sigma^{-1}(T(x)-\mu)$; to express a vector field in the coordinates $\mu$ we multiply by the Jacobian $D_\eta\mu=\Sigma$, which gives
\[
\xi_x=T(x)-\mu .
\]

\emph{(b)} The bracket does not depend on coordinates (B3), so we compute it in the coordinates $\mu$. By (a), $D\xi_x=-I$ for every $x$, so
\[
[\xi_x,\xi_y]=(D\xi_y)\,\xi_x-(D\xi_x)\,\xi_y=-\xi_x+\xi_y .
\]

\emph{(c)} With $g=1/(\nu+d)$ we have $g'=-g^2$. Substituting this and (b) into \eqref{eq:counted} gives $[\txi_x,\txi_y]=g^2(\xi_y-\xi_x)-g^2(\xi_y-\xi_x)=0$. For the formula, (a) turns the flow \eqref{eq:flow} into $\dot\mu=(T(x)-\mu)/(\nu+d)$, which says
\[
\frac{d}{d\nu}\bigl[(\nu+d)\,\mu\bigr]=T(x) .
\]
So each observation adds $T(x)$ to the quantity $(\nu+d)\,\mu$, which starts at $n_0\,\mu(\theta_0)$. After $n$ observations it equals $n_0\,\mu(\theta_0)+\sum_tT(x_t)$, and $\nu+d=n_0+n$. \hfill$\blacksquare$

(The identities of Assumption~\ref{ass:regular}(iv) were stated in the coordinates $\theta$ and used in the coordinates $\eta$. This is legitimate: under a change of coordinates the Hessian transforms as $G$ does, apart from extra terms proportional to the score, which has mean zero.)

\section{Proof of Theorem~\ref{thm:main}}\label{app:main}

\emph{Step 1: the learning rate is $1/(\nu+d)$.} By \eqref{eq:counted}, order invariance says
\[
[\xi_x,\xi_y]=-\frac{g'(\nu)}{g(\nu)^2}\,(\xi_y-\xi_x)\qquad\text{for all }x,y\text{ and all }\nu\in I.
\]
This holds for every $y$, so it holds on average when $y$ is drawn from the model itself. We know both averages: Lemma~\ref{lem:recency} gives $\E_\theta[\xi_x,\xi_Y]=-\xi_x$ on the left, and $\E_\theta[\xi_Y]=0$ on the right. So
\[
-\xi_x=\frac{g'(\nu)}{g(\nu)^2}\,\xi_x .
\]
Some $\xi_x(\theta)$ is non-zero, so $g'=-g^2$. Equivalently $(1/g)'=1$, so $1/g=\nu+d$. Substituting back,
\begin{equation}\label{eq:star}
[\xi_x,\xi_y]=\xi_y-\xi_x\qquad\text{for all }x,y.
\end{equation}

\emph{Step 2: subtracting a reference update gives commuting fields.} The fields $\xi_x$ do not commute, but \eqref{eq:star} says they fail to in a very regular way. Fix $a_0\in\X$ and set
\[
L_x(\theta)=\log\frac{p(x;\theta)}{p(a_0;\theta)},\qquad Z_x=\xi_x-\xi_{a_0}=G^{-1}\nabla L_x .
\]
Expanding the bracket and applying \eqref{eq:star} to each term,
\[
[Z_x,Z_y]=[\xi_x,\xi_y]-[\xi_x,\xi_{a_0}]-[\xi_{a_0},\xi_y]
=(\xi_y-\xi_x)-(\xi_{a_0}-\xi_x)-(\xi_y-\xi_{a_0})=0 .
\]

\emph{Step 3: the fields $Z_x$ span every direction.} We need enough of these fields to build a basis. Suppose, at some $\theta$, a vector $v$ satisfies $v\cdot\nabla L_x=0$ for all $x$. Then $v\cdot\nabla\ell_x$ takes the same value for every $x$. The score has mean zero, so that value is zero, and $v^\top G\,v=\E_\theta[(v\cdot\nabla\ell_X)^2]=0$. Since $G$ is positive definite, $v=0$. So the gradients $\nabla L_x$ span $\R^k$, and so do the vectors $Z_x=G^{-1}\nabla L_x$.

\emph{Step 4: a basis.} By Step 3 we can choose reference points $a_1,\dots,a_k\in\X$ with $Z_{a_1},\dots,Z_{a_k}$ linearly independent at some point. In general, vector fields that are independent at one point need not be independent elsewhere. But the $Z_x$ commute (Step 2) and span every direction (Step 3), and on a connected set this is enough: fields chosen from such a family that are independent at one point are independent at every point (Lemma~\ref{lem:basis}, Appendix~\ref{app:basis}). So $Z_{a_1},\dots,Z_{a_k}$ form a basis of $\R^k$ at every point of $\Theta$, and every other field can be written
\[
Z_x=\sum_iT_i\,Z_{a_i},
\]
where the coefficients $T_i$ are functions of $\theta$ and also depend on $x$.

\emph{Step 5: the coefficients do not depend on $\theta$.} This is the heart of the proof. For each $j$, the fields $Z_{a_j}$ and $Z_x$ commute, so by the product rule (B2),
\[
0=[Z_{a_j},Z_x]=\sum_i(\nabla T_i\cdot Z_{a_j})\,Z_{a_i}+\sum_iT_i\,[Z_{a_j},Z_{a_i}] .
\]
The second sum vanishes because the $Z_{a_i}$ commute. The $Z_{a_i}$ are linearly independent, so every coefficient in the first sum is zero:
\[
\nabla T_i\cdot Z_{a_j}=0\qquad\text{for all }i,j .
\]
That is, $T_i$ has zero derivative in each of the directions $Z_{a_1},\dots,Z_{a_k}$. These are all directions, so $\nabla T_i=0$, and since $\Theta$ is connected, $T_i$ is constant in $\theta$. It depends only on $x$; write $T(x)=(T_1(x),\dots,T_k(x))$.

\emph{Step 6: integrate.} Set $\eta_i=L_{a_i}$, so that $Z_{a_i}=G^{-1}\nabla\eta_i$. Because the $T_i(x)$ are constants, they pass inside the gradient, and Step 4 reads
\[
G^{-1}\nabla L_x=\sum_iT_i(x)\,G^{-1}\nabla\eta_i=G^{-1}\nabla\bigl(T(x)\cdot\eta\bigr).
\]
So $\nabla\bigl(L_x-T(x)\cdot\eta\bigr)=0$ on the connected set $\Theta$, and
\[
\log\frac{p(x;\theta)}{p(a_0;\theta)}=T(x)\cdot\eta(\theta)+c(x)
\]
with $c(x)$ independent of $\theta$. Exponentiating gives the claim, with $h(x)=e^{c(x)}$ and $A(\theta)=-\log p(a_0;\theta)$. Finally, the gradients $\nabla\eta_i=G\,Z_{a_i}$ are linearly independent at every point, so $\eta$ has invertible Jacobian. \hfill$\blacksquare$

\section{A basis at one point is a basis everywhere}\label{app:basis}

This appendix proves the fact used in Step 4 of the proof of Theorem~\ref{thm:main}. There it is applied to the family $\mathcal{V}=\{Z_x:x\in\X\}$ and the fields $V_i=Z_{a_i}$.

\begin{lemma}\label{lem:basis}
Let $\mathcal{V}$ be a family of continuously differentiable vector fields on an open, connected set $\Theta\subseteq\R^k$. Suppose that any two fields in $\mathcal{V}$ commute, and that at every point of $\Theta$ the fields in $\mathcal{V}$ span $\R^k$. If $V_1,\dots,V_k\in\mathcal{V}$ are linearly independent at one point of $\Theta$, then they are linearly independent at every point.
\end{lemma}

\begin{proof}
Let $c\in\R^k$ be non-zero and set $W=\sum_ic_iV_i$. We show that $W$ vanishes nowhere; since $c$ is arbitrary, this is the claim.

Let $N\subseteq\Theta$ be the set of points where $W$ vanishes. It is closed, because $W$ is continuous. It does not contain the point at which the $V_i$ are independent. Since $\Theta$ is connected, it suffices to show that $N$ is open, for then $N$ is empty.

So let $\theta_1\in N$. The bracket is linear in each argument, so $W$ commutes with every field in $\mathcal{V}$. A vector field that commutes with $V$ is carried to itself by the flow of $V$ \citep[Theorem~9.42]{lee2013}; in particular the flow of $V$ carries zeros of $W$ to zeros of $W$. Hence $W$ vanishes at every point that can be reached from $\theta_1$ by following flows of fields in $\mathcal{V}$. Such points fill a neighbourhood of $\theta_1$: choose $U_1,\dots,U_k\in\mathcal{V}$ that form a basis at $\theta_1$, and consider the map
\[
(t_1,\dots,t_k)\ \longmapsto\ \Flow{U_1}{t_1}\circ\dots\circ\Flow{U_k}{t_k}(\theta_1).
\]
Its partial derivatives at the origin are the vectors $U_i(\theta_1)$, which are linearly independent, so by the inverse function theorem its image contains a neighbourhood of $\theta_1$. Thus $N$ is open.
\end{proof}

\section{Proof of Proposition~\ref{prop:general}}\label{app:general}

\emph{The learning rate.} By \eqref{eq:counted},
\[
[\xi_x,\xi_y]=-\frac{g'(\nu)}{g(\nu)^2}\,(\xi_y-\xi_x)\qquad\text{for all }x,y,\nu .
\]
The left side does not depend on $\nu$, and by the spanning assumption some $\xi_y-\xi_x$ is non-zero. So $\rho=-g'/g^2$ is a constant. Then $(1/g)'=\rho$, so $g=1/(\rho\nu+d)$, and
\begin{equation}\label{eq:rho}
[\xi_x,\xi_y]=\rho\,(\xi_y-\xi_x)\qquad\text{for all }x,y.
\end{equation}

This is (a).

\emph{Commuting fields with constant coefficients.} Let $Z_x=\xi_x-\xi_{x_0}$. As in Step 2 of Theorem~\ref{thm:main}, \eqref{eq:rho} gives $[Z_x,Z_y]=0$. By assumption the $Z_x$ span $\R^k$ at every point. Choose $a_1,\dots,a_k$ with $Z_{a_1},\dots,Z_{a_k}$ linearly independent at one point; by Lemma~\ref{lem:basis} they form a basis at every point of $\Theta$. As in Step 5, $Z_x=\sum_iT_i(x)\,Z_{a_i}$ on $\Theta$, with coefficients that do not depend on $\theta$.

\emph{The loss.} Set $\eta_i=\Lcal_{x_0}-\Lcal_{a_i}$, so that $Z_{a_i}=G^{-1}\nabla\eta_i$. Since $Z_x=G^{-1}\nabla(\Lcal_{x_0}-\Lcal_x)$, the previous step reads $\nabla\bigl(\Lcal_{x_0}-\Lcal_x-T(x)\cdot\eta\bigr)=0$ on the connected set $\Theta$. Hence
\[
\Lcal_x(\theta)=\Lcal_{x_0}(\theta)-\eta(\theta)\cdot T(x)+c(x),
\]
which is (b) with $B=\Lcal_{x_0}$. The gradients $\nabla\eta_i=G\,Z_{a_i}$ are linearly independent, so $\eta$ has invertible Jacobian.

\emph{Coordinates.} Commuting, linearly independent vector fields are coordinate directions \citep[Theorem~9.46]{lee2013}: around any point there are coordinates $\mu$ in which $Z_{a_i}$ is the $i$th unit vector. In these coordinates $Z_x$ is the constant vector $T(x)$.

\emph{The reference field.} It remains to find $\xi_{x_0}$ in these coordinates. Since $\xi_x=Z_x+\xi_{x_0}$, equation \eqref{eq:rho} gives
\[
[Z_x,\xi_{x_0}]=[\xi_x,\xi_{x_0}]=\rho\,(\xi_{x_0}-\xi_x)=-\rho\,Z_x .
\]
The field $Z_x$ is constant, so its Jacobian vanishes and the left side is $(D\xi_{x_0})\,T(x)$. Thus $(D\xi_{x_0})\,T(x)=-\rho\,T(x)$ for every $x$. The vectors $T(x)$ include the unit vectors $T(a_i)$, so $D\xi_{x_0}=-\rho I$, and $\xi_{x_0}=b-\rho\,\mu$ for a constant vector $b$. Therefore
\[
\xi_x=Z_x+\xi_{x_0}=T(x)+b-\rho\,\mu ,
\]
which is (c). \hfill$\blacksquare$

\end{document}